\documentclass[11pt]{article}
\pdfoutput=1
\usepackage[utf8]{inputenc}
\usepackage[T1]{fontenc}
\usepackage{lmodern}
\usepackage[margin=1in]{geometry}
\usepackage{graphicx}
\usepackage{booktabs}
\usepackage{tabularx}
\usepackage{array}
\usepackage{caption}
\usepackage{float}
\usepackage[hidelinks]{hyperref}
\usepackage{microtype}
\makeatletter\renewcommand{\@biblabel}[1]{}\makeatother
\hypersetup{pdftitle={When Should a NOVA Classifier Abstain? Benchmarking Model Uncertainty Against Expert Disagreement},pdfauthor={Saqib Hussain Bangash, Tanzeel Abbas, Muhammad Atif Saeed},pdfsubject={NOVA classification, selective prediction, expert disagreement}}
\title{When Should a NOVA Classifier Abstain? Benchmarking Model Uncertainty Against Expert Disagreement}
\author{Saqib Hussain Bangash$^{1}$, Tanzeel Abbas$^{2}$, Muhammad Atif Saeed$^{1}$\\[0.4em]
\small $^{1}$FAST-NUCES, Islamabad, Pakistan\\
\small $^{2}$COMSATS University Islamabad, Islamabad, Pakistan\\
\small \texttt{i257634@isb.nu.edu.pk} (S.H.B.), \texttt{tanzeelabbas114@gmail.com} (T.A.),\\
\small \texttt{atif.saeed@isb.nu.edu.pk} (M.A.S.)}
\date{}
\begin{document}\maketitle
\begin{abstract}
We examined whether the uncertainty of an automated NOVA classifier corresponds to disagreement among expert raters. Nutrient and ingredient models were developed in a family-stratified analytic sample of 120,058 Open Food Facts products, using product-family-grouped training, calibration and test partitions. Model uncertainty was then evaluated against the expert votes reported by Braesco et al. for 120 marketed foods, each rated by 159 evaluators. Temperature-scaled ingredient-model uncertainty correlated with expert vote entropy (three-seed mean Spearman rho 0.8502, 95\% interval [0.794, 0.886]) and distinguished the 17 disputed foods from clear foods (AUC 0.9044). All majority classes in this sample were NOVA 3 or NOVA 4. In a simulated review workflow, abstention directed a disproportionate share of the disputed foods to expert review while retaining high accuracy on the accepted foods. Internal ingredient-model scores are reported against rule-derived Open Food Facts labels and therefore include rule recovery. In a separate external evaluation, a nine-nutrient model trained on Open Food Facts obtained macro-F1 0.6896 on 2,971 human-derived FNDDS foods. In a separate exact-subset replication using nested cross-validation, macro-F1 was 0.8174 for tuned LightGBM and 0.8169 for the replicated histogram gradient boosting model (p = 0.973). These findings support further assessment of disagreement-aware abstention for expert-review triage, including validation in a second multi-rater protocol.
\end{abstract}

\section{Introduction}
NOVA sorts foods into four groups by extent and purpose of industrial processing: NOVA 1 unprocessed or minimally processed, NOVA 2 processed culinary ingredients, NOVA 3 processed, and NOVA 4 ultra-processed (Monteiro et al. 2018, 2019). Hand assignment does not scale to branded databases with millions of products. Automated assignment is established: nutrient profiles and ingredient text both predict NOVA group (Menichetti et al. 2023; Hu et al. 2023). Less attention has been given to deciding which predictions should be referred for human review.

Two features of previous evaluations are relevant here. First, branded databases list flavours, pack sizes and country variants of the same product. A random split can therefore place one variant in training and another in test, so the test score partly measures variant recognition. Gören et al. (2026) kept identical nutrient profiles in single folds. They named product-family grouping, external validation, calibration and abstention as future work. Second, experts disagree on the reference label itself. Braesco et al. (2022) reported Fleiss kappa 0.32 among 159 specialists rating 120 marketed French foods. Trained certified coder pairs reached kappa 0.75 (Sneed et al. 2023). Two coders rating 4,605 NHANES items reached kappa 0.46 (Du et al. 2026). A classifier that returns a label for every food gives no indication of which assignments specialists would be likely to dispute. Prior work scores models against consensus or rule-derived labels. Our literature search, bounded to 10 December 2026, found no prior study that benchmarks calibrated NOVA abstention against measured per-item expert disagreement.

We evaluate model uncertainty as a proxy for expert disagreement, not as a direct measure of classification error. The test is whether model uncertainty identifies the individual foods that experts dispute. Models are trained under product-family-grouped validation. Probabilities are calibrated on a grouped calibration partition, and abstention thresholds are set before testing. Three quantities are distinguished throughout. Expert disagreement is variation in human assignments, measured by vote entropy and majority share. Model uncertainty is 1 minus the maximum class probability. Classification error is an incorrect hard prediction relative to a stated reference.

This paper makes four contributions. It benchmarks model uncertainty against the preserved Braesco expert vote distributions. It shows that abstention routes disputed foods to simulated expert review. It reports branded-food performance under family-grouped validation and transport to external human-derived FNDDS foods. It replicates the closest prior benchmark, Gören et al. (2026), on its exact subset and compares against it on the same folds. The classifier, calibrators and abstention rule are established methods. The contribution is their validation and the comparison with measured expert disagreement. Table~\ref{tab:1} summarises the main results.

\begin{table}[htbp]\centering\small
\caption{Summary of main results. Detail and intervals are in Section~\ref{sec:results}.}\label{tab:1}
\begin{tabularx}{\textwidth}{@{}>{\raggedright\arraybackslash}p{0.46\textwidth}>{\raggedright\arraybackslash}X@{}}
\toprule
Question & Result\\
\midrule
Does uncertainty separate clear from disputed foods? & Disputed-food AUC 0.9044; rho 0.8502 [0.794, 0.886] with vote entropy, 120 foods\\
Does abstention route disputed foods to review? & Seed 42, temperature scaling, 80\% target coverage: 217 reviews/1,000 catch 70.6\% of disputed foods (94 of 120 retained)\\
Branded nutrient model vs fixed HGB comparator & Macro-F1 0.8086 vs 0.761, three seeds\\
Ingredient and hybrid models & Macro-F1 0.9065 (three seeds) and 0.9173 (hybrid, seed 42)\\
External FNDDS transport & Macro-F1 0.6896, three seeds, 2,971 foods\\
Exact-subset benchmark replication & 0.8174 vs 0.8169 replicated; no detectable difference (p = 0.973)\\
\bottomrule
\end{tabularx}
\end{table}

\section{Related work}
Menichetti et al. (2023) showed nutrient profiles predict manual NOVA labels with high discrimination. Gören et al. (2026) applied repeated nested group cross-validation and reached accuracy 0.921 and macro-F1 0.814. Eight of their repeated-profile groups carried conflicting labels, which shows that identical nutrient profiles can belong to different NOVA groups. Hu et al. (2023) found that ingredient text outperforms nutrient facts and transfers imperfectly across countries. Large Open Food Facts models report accuracy around 80 to 85\% under stratified cross-validation (Arora et al. 2025, arXiv preprint).

The interpretation of each result depends on how its reference labels were produced. Open Food Facts NOVA groups are rule-derived from category and ingredient markers. Performance against them therefore measures agreement with database-assigned labels. Ingredient models may also recover parts of the assignment rules. We therefore include two further evaluations, based on human-derived FNDDS labels and Braesco expert vote distributions.

Braesco et al. (2022) provide per-item data on expert disagreement. Agreement depends on the rating protocol. Trained certified coders reached 88.3\% concordance, but adjudication hides the original disagreement (Sneed et al. 2023). Reducing such data to a single hard label discards the distribution of expert opinion. We retain that distribution where individual votes are available.

Selective classification trades coverage for risk by refusing low-confidence cases (Geifman and El-Yaniv 2017). Temperature scaling is the standard post-hoc calibrator (Guo et al. 2017). Vector and Dirichlet calibration can also correct class-prior shift, which temperature scaling cannot (Kull et al. 2019). Calibrated selective classification extends calibration to the accepted subset (Fisch et al. 2022). We use these methods with grouped branded-food validation, an external transport evaluation and the Braesco vote distributions.

\section{Materials and methods}
\subsection{Branded-food data and product families}\label{sec:families}
We downloaded the Open Food Facts bulk export (Open Food Facts contributors 2026) on 9 December 2026. It held 4,954,788 products, of which 1,208,937 carried a NOVA group. The database is licensed under ODbL 1.0 with contents under DbCL 1.0. Filters required a brand, a category, a product name, ingredient text, completeness of a nine-nutrient panel (energy in kcal per 100 g, and protein, carbohydrate, sugars, fat, saturated fat, fibre, salt and sodium in g per 100 g), plausible nutrient ranges, and barcode deduplication. Filtering left 592,984 eligible products: NOVA 1, 89,278; NOVA 2, 13,392; NOVA 3, 141,461; NOVA 4, 348,853. A family-stratified analytic sample of 120,058 products was drawn with seed 42.

Open Food Facts has no product-family identifier, so we constructed one. Keys combine normalised first brand, a name stem with flavour, variant, unit and pack-size tokens removed, and first category tag. This gives 526,616 families among eligible products, with 18.1\% of products in multi-product families. Families are a constructed grouping for validation. All main splits keep each family in one partition, so variants of one product cannot appear in both training and test data (audit in Appendix~\ref{app:families}).

\subsection{Models, calibration and abstention}
Two input tracks were considered: nutrients only, and ingredient text. The nutrient model was LightGBM using an expanded 19-nutrient panel. In addition to the nine nutrients above, this panel contained calcium, potassium, cholesterol, trans fat, monounsaturated and polyunsaturated fat, vitamin C, iron, vitamin A and vitamin D, using the per-100 g columns in the export. A nine-nutrient version was used for FNDDS, where only that panel could be harmonised. LightGBM hyperparameters were selected by inner grouped cross-validation on the training partition. The selected configuration used 600 trees, learning rate 0.04, 127 leaves, minimum child size 20, balanced class weights, and subsample and column-subsample fractions of 0.9. The ingredient model was word plus character TF-IDF logistic regression (word 1 to 2 grams, character 3 to 5 grams, 50,000 features each, minimum document frequency 5, sublinear scaling, balanced class weights, C = 10). The hybrid model was a convex combination of nutrient and ingredient probabilities. Its weight (0.55) was chosen from grouped out-of-fold training predictions at seed 42. The hybrid was fitted and evaluated at seed 42 only. No synthetic oversampling was used.

For comparison on the branded data, we also fitted a fixed histogram gradient boosting (HGB) comparator with 300 iterations, learning rate 0.06, 31 leaves and balanced class weights. It used the same expanded nutrient features, family splits and seeds (42, 1 and 2) as the nutrient LightGBM model. It was neither tuned nor calibrated.

Splits reserved about 70\% of the analytic sample for training, 15\% for grouped calibration and 15\% for testing. Headline models were refit at seeds 42, 1 and 2. Each seed changed both the split and the model seed. Means and standard deviations over the three seeds are reported. Temperature, vector and Dirichlet calibrators were fitted on the grouped calibration partition, separately for each seed, and were not fitted on the test partition, FNDDS or Braesco foods. The branded-food results use Dirichlet calibration. The primary Braesco analysis and the simulated workflow use temperature scaling, and the external headline pipeline uses vector calibration.

The abstention score was model uncertainty. Thresholds for target coverage were obtained from calibration quantiles before testing, including external testing. In the simulated expert-review workflow, reviewed items were replaced by an expert assignment. The main scenarios treat the expert as correct on reviewed items. Appendix~\ref{app:workflow} gives a sensitivity analysis for assumed expert reliability of 70\% to 95\%. Braesco accuracy is measured against the majority class, whereas Open Food Facts accuracy is measured against rule-derived labels.

\subsection{External FNDDS foods}
The nutrient model trained on Open Food Facts was applied unchanged to 2,971 foods from the Food and Nutrient Database for Dietary Studies (FNDDS) with human-derived NOVA labels (class counts 339, 54, 466 and 2,112). The nutrient data and labels were taken from Menichetti et al. (2023) and the accompanying Zenodo deposit (Menichetti and Ravandi 2023). The label set reconciles by provenance into 2,484 manually assigned foods, 478 single-ingredient migrations and 9 manual additions. We therefore describe the full set as human-derived rather than manually assigned.

FNDDS nutrients were harmonised to the nine-nutrient Open Food Facts panel. Log-transformed nutrient values were inverted, sodium was expressed in g per 100 g, salt was calculated as 2.5 times sodium, and energy was calculated using Atwater factors of 4, 4, 9 and 2 kcal/g for protein, carbohydrate, fat and fibre. The headline external pipeline was the LightGBM nine-nutrient model with vector calibration fitted on Open Food Facts. An ExtraTrees model with 300 trees was also evaluated at seed 42 as a comparator.

\subsection{Expert-disagreement benchmark}\label{sec:braescomethod}
Braesco supplementary tables give per-item assignment counts for 120 marketed foods with ingredient lists, each rated by 159 evaluators. Majority classes are NOVA 4 for 102 foods and NOVA 3 for 18, with no NOVA 1 or NOVA 2 majority. For each food we derived the vote distribution, majority share and vote entropy. Disputed foods were defined by a majority share below 60\%, and clear foods by a majority share of at least 60\%; 17 foods were disputed. The ingredient model was trained on the family-grouped Open Food Facts split and applied to Braesco lists without Braesco tuning.

The primary endpoint was Spearman correlation between model uncertainty and expert vote entropy. Supporting endpoints were disputed-food AUC, majority agreement, abstention capture and Brier score against the vote distribution. Disputed-food AUC uses model uncertainty as the score and disputed foods as the positive class, so values above 0.5 mean that disputed foods received higher uncertainty than clear foods. Macro-F1 is not reported on these foods, because only two majority classes exist. Intervals are 95\% percentile bootstrap intervals from 10,000 resamples of foods, with metrics averaged over seeds 42, 1 and 2 within each resample.

\subsection{Exact-subset replication and head-to-head}\label{sec:repmethod}
Gören et al. (2026) is the closest prior benchmark, so we replicated it before comparing against it. Their analytical subset was identified from the source data of Menichetti et al. (2023): one sheet lists exactly 2,484 manual food codes. Joining those codes to the FNDDS nutrient matrix gives class counts of 228, 50, 333 and 1,873, 2,160 unique exact nutrient profiles, 267 repeated-profile groups covering 591 records, and 8 label-conflict groups covering 17 records. Each figure matches the published values exactly.

The replication followed the published protocol. The outer loop was three repeats of five-fold stratified group cross-validation, with groups defined by exact 99-nutrient profile. The inner loop was three-fold selection from the published grids. The models were logistic regression, support vector machine, random forest, histogram gradient boosting and a prior baseline. No code, fold assignments or per-fold selections were deposited with that article. Bit-exact replication is therefore not possible, and this is a close re-implementation. Our tuned LightGBM ran on the same outer folds. It was compared with the replicated histogram gradient boosting model on macro-F1, using the corrected resampled t-test of Nadeau and Bengio (2003). For selective prediction in this replication, temperature scaling was fitted on a calibration fold within each outer training set, an 80\% coverage target was applied, and results were averaged over the 15 outer folds.

\section{Results}\label{sec:results}
\subsection{Expert disagreement: uncertainty separates clear from disputed foods}
Ingredient-model uncertainty separated clear from disputed foods. Across seeds 42, 1 and 2, the temperature-scaled model gave Spearman rho 0.8502 (SD 0.0116) between uncertainty and expert vote entropy, disputed-food AUC 0.9044 (SD 0.0034; bootstrap interval [0.849, 0.951]) and majority agreement 0.8889 (SD 0.0048), with interval for rho [0.794, 0.886] (Table~\ref{tab:2}, Figure~\ref{fig:1}). The correlation is positive, so model uncertainty increased with expert vote entropy. Vector calibration raised majority agreement to 0.9222 (SD 0.0127), with mean rho 0.8414 (SD 0.0245). Against the expert vote distribution, Brier score fell from 0.0790 raw to 0.0734 (temperature), 0.0647 (vector) and 0.0632 (Dirichlet). All four values are lower, and therefore better, than the global empirical vote baseline at 0.1082. Always predicting the majority class, NOVA 4, gives majority agreement of 0.850 (102 of 120 foods). This constant predictor is distinct from the global empirical vote baseline used for the Brier score. It assigns the same label to every food and therefore cannot rank foods by disagreement. A random ranking has expected disputed-food AUC 0.5. Randomly reviewing 26 of the 120 foods would be expected to include 21.7\% of the disputed foods, compared with 70.6\% for the seed-42 uncertainty ranking (Section~\ref{sec:abstention}). Robustness checks and threshold sensitivity are reported in Appendix~\ref{app:braesco}.

\begin{table}[htbp]\centering\small
\caption{Braesco marketed foods, 120 foods, 159 evaluators each, 17 disputed. Rho is Spearman correlation between model uncertainty and expert vote entropy.}\label{tab:2}
\begin{tabularx}{\textwidth}{@{}Xccc@{}}
\toprule
Model & Rho & Disputed AUC & Majority agreement\\
\midrule
Ingredient TF-IDF, temperature, three seeds & 0.8502 (SD 0.0116) & 0.9044 & 0.8889\\
Ingredient TF-IDF, vector, three seeds & 0.8414 (SD 0.0245) & 0.9105 & 0.9222\\
Always NOVA 4 (majority class) & -- & -- & 0.850\\
\midrule
\multicolumn{4}{@{}l}{\textit{Brier score vs expert vote distribution}}\\
Raw / temperature / vector / Dirichlet & \multicolumn{3}{c}{0.0790, 0.0734, 0.0647, 0.0632}\\
Global empirical vote baseline & \multicolumn{3}{c}{0.1082}\\
\bottomrule
\end{tabularx}
\end{table}

\begin{center}\begin{minipage}{\textwidth}\centering\includegraphics[width=0.80\textwidth]{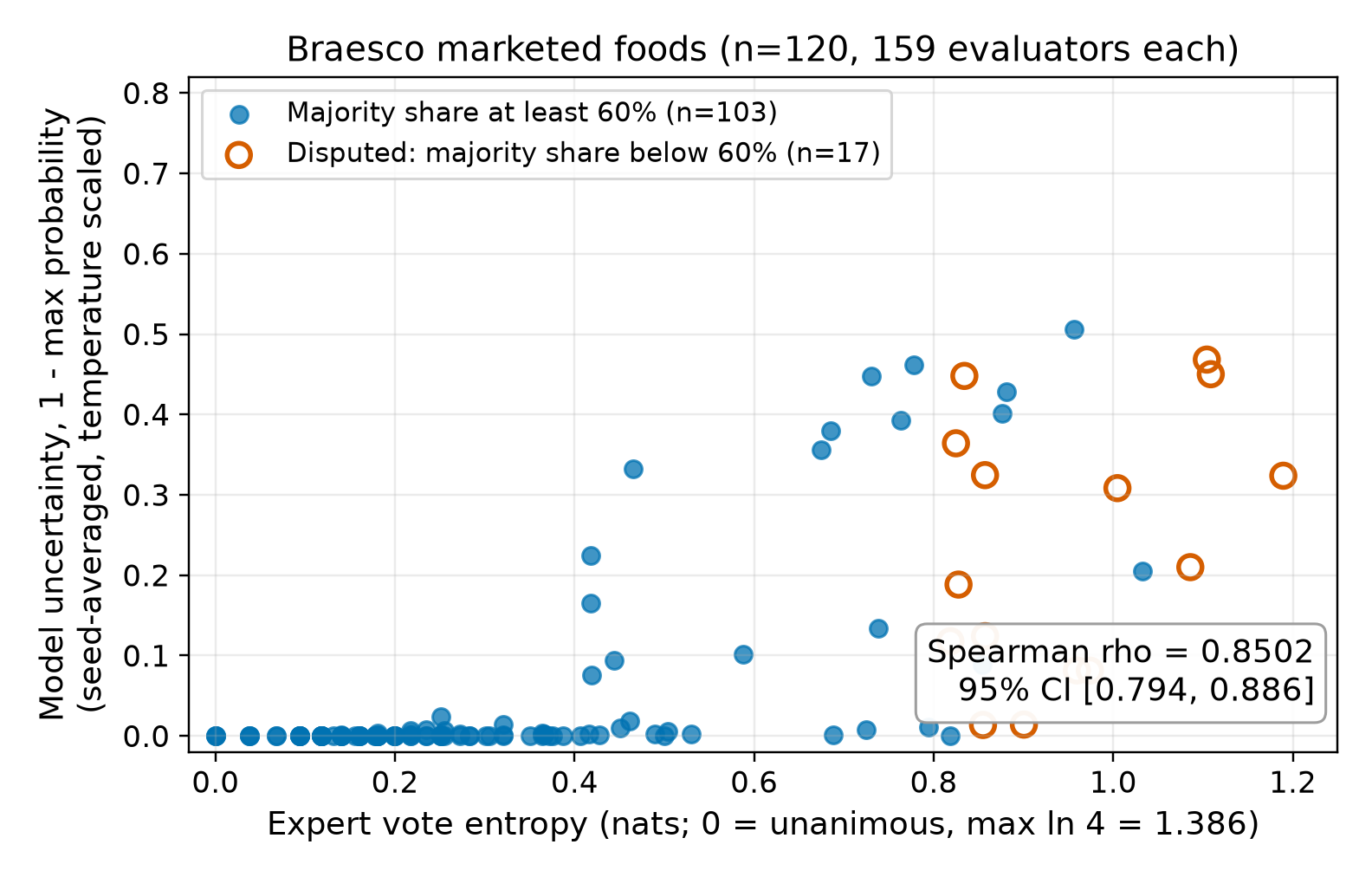}\captionof{figure}{Model uncertainty against expert vote entropy for 120 Braesco marketed foods (159 evaluators each); orange circles are disputed foods (majority share below 60\%, n=17). Points show seed-averaged uncertainty. The reported rho (0.8502) is the three-seed mean, with 95\% bootstrap interval [0.794, 0.886], as in the text.}\label{fig:1}\end{minipage}\end{center}

\subsection{Abstention routes disputed foods to review}\label{sec:abstention}
Abstaining on the 20\% most uncertain Braesco foods captured 68.6\% of disputed foods, averaged over three seeds. The simulated workflow used the seed-42 temperature-scaled model. At the 80\% target-coverage threshold it retained 94 of 120 Braesco foods; 26 foods (217 per 1,000) were referred for review, including 12 of the 17 disputed foods (70.6\%), and selective accuracy on the accepted foods was 0.979. The exact top-20\% rule above reviews 24 foods.

The corresponding Open Food Facts workflow also used seed 42 and temperature scaling, at 80\% target coverage. The ingredient model referred 202 of every 1,000 products (79.8\% realised coverage), including 79.2\% of its errors, and selective macro-F1 on the accepted products was 0.969. The nutrient model referred 201 per 1,000 (79.9\% realised coverage), including 45.5\% of its errors, with selective macro-F1 0.861. These values differ from the exact ranked 80\% coverage values in Appendix~\ref{app:selective} (0.971 for the ingredient model and 0.862 for the nutrient model), because a threshold set on the calibration partition does not retain exactly 80\% of the test set. Selective scores should be read together with coverage, since the most uncertain cases have been removed. At equal coverage, calibrated ranking had lower risk-coverage area than random and raw-confidence ranking, with paired bootstrap intervals excluding zero (Appendix~\ref{app:selective}).

\subsection{Branded-food performance}
Table~\ref{tab:3} gives the branded-food results under family-grouped validation. Across three seeds, the tuned and Dirichlet-calibrated nutrient model obtained accuracy 0.8167 (SD 0.0021) and macro-F1 0.8086 (SD 0.0026), compared with accuracy 0.761 and macro-F1 0.761 for the fixed HGB comparator. The two models differed in model class, tuning and calibration, so this comparison does not isolate any one of those factors. The exact-subset comparison with Gören et al. (2026) is reported in Section~\ref{sec:represults}. The ingredient model obtained accuracy 0.9463 (SD 0.0024) and macro-F1 0.9065 (SD 0.0085), and the hybrid model accuracy 0.9436 and macro-F1 0.9173 at seed 42. Both internal figures are rule recovery against rule-derived Open Food Facts labels, not expert accuracy. For the nutrient model, three-seed mean expected calibration error was 0.0156 under temperature scaling and 0.0054 under Dirichlet calibration; the corresponding three-seed Brier scores were 0.2785 and 0.2633. Seed-42 detail is in Appendix~\ref{app:calibration}.

\begin{table}[htbp]\centering\small
\caption{Main branded-food results, Open Food Facts analytic sample of 120,058 products, family-grouped test. Three-seed means unless stated; LightGBM and ingredient results use Dirichlet calibration.}\label{tab:3}
\begin{tabularx}{\textwidth}{@{}Xcc@{}}
\toprule
Model & Accuracy & Macro-F1\\
\midrule
Fixed HGB comparator, nutrient, uncalibrated & 0.761 & 0.761\\
Our nutrient LightGBM, Dirichlet & 0.8167 (SD 0.0021) & 0.8086 (SD 0.0026)\\
Our ingredient TF-IDF, Dirichlet & 0.9463 (SD 0.0024) & 0.9065 (SD 0.0085)\\
Our hybrid, seed 42 only & 0.9436 & 0.9173\\
\bottomrule
\end{tabularx}
\end{table}

\subsection{External transport to FNDDS}
The LightGBM headline pipeline with vector calibration obtained accuracy 0.8122 (SD 0.0057) and macro-F1 0.6896 (SD 0.0069) on 2,971 FNDDS foods across three seeds (Table~\ref{tab:4}). For the seed-42 vector-calibrated model, the 80\% target-coverage threshold retained 80.6\% of foods, with selective macro-F1 0.743. Expected calibration error at seed 42 was slightly higher after vector calibration than for the raw probabilities (0.023 versus 0.019), although accuracy and macro-F1 improved. Further external results, including per-class values and confusion counts, are given in Appendix~\ref{app:fndds}.

\begin{table}[htbp]\centering\small
\caption{External FNDDS results, 2,971 foods, with calibrators fitted on Open Food Facts only. The headline LightGBM result is a three-seed mean; ExtraTrees and selective results are for seed 42.}\label{tab:4}
\begin{tabularx}{\textwidth}{@{}Xcc@{}}
\toprule
Model and calibration & Accuracy & Macro-F1\\
\midrule
LightGBM vector, three-seed headline & 0.8122 (SD 0.0057) & 0.6896 (SD 0.0069)\\
ExtraTrees temperature, seed 42 & 0.8236 & 0.6994\\
Selective LightGBM, vector, seed 42, 80\% target, retained 80.6\% & -- & 0.743\\
\bottomrule
\end{tabularx}
\end{table}

\subsection{Exact-subset replication and head-to-head}\label{sec:represults}
On the exact 2,484-food subset, our re-implementation gave histogram gradient boosting accuracy 0.9246 and macro-F1 0.8169 (SD 0.0381), compared with published values of 0.921 and 0.814 (SD 0.029). Random forest macro-F1 was 0.7875, compared with 0.788 published (Table~\ref{tab:5}). On the same outer folds, tuned LightGBM obtained accuracy 0.9269 and macro-F1 0.8174. The paired macro-F1 difference, LightGBM minus replicated histogram gradient boosting, was +0.0005 (corrected resampled t-test over the 15 outer folds, p = 0.973). There was no detectable difference at full coverage. With temperature scaling and an 80\% coverage target, mean selective macro-F1 over the 15 folds was 0.9180 and 78.8\% of foods were retained. Replication detail is given in Appendix~\ref{app:replication}.

\begin{table}[htbp]\centering\small
\caption{Exact-subset replication and head-to-head, 2,484 foods, 15 outer folds. The replication is a close re-implementation rather than bit-exact; the selective row uses temperature scaling at an 80\% coverage target.}\label{tab:5}
\begin{tabularx}{\textwidth}{@{}Xcc@{}}
\toprule
Item & Accuracy & Macro-F1\\
\midrule
Published histogram gradient boosting & 0.921 & 0.814\\
Replicated histogram gradient boosting & 0.9246 & 0.8169\\
Our LightGBM (difference +0.0005, p = 0.973) & 0.9269 & 0.8174\\
Selective, calibrated variant, 78.8\% retained & -- & 0.9180\\
\bottomrule
\end{tabularx}
\end{table}

\section{Discussion}
In the Braesco sample, ingredient-model uncertainty increased with expert vote entropy and separated clear from disputed foods. Uncertainty could therefore be used to prioritise foods for expert review, rather than treating all automated assignments alike. The review fraction is set by the coverage target. The appropriate operating point depends on review capacity and the cost of residual errors.

The other evaluations place this result in context. Calibrators and thresholds fitted on Open Food Facts were applied to human-derived FNDDS foods without refitting. On the exact Gören et al. (2026) subset, tuned LightGBM and replicated HGB showed no detectable difference in full-coverage macro-F1. Selective prediction therefore provided an additional operating characteristic, not an improvement in full-coverage classification.

\subsection{Limitations and future work}
\textbf{Limitations.} The expert-disagreement evidence comes from one French protocol (Braesco et al. 2022) with 17 disputed foods. No food had a NOVA 1 or NOVA 2 majority, so the result does not establish how uncertainty performs across all four classes or in other settings. Open Food Facts labels are rule-derived, and the internal results apply to documented branded products meeting the inclusion criteria. The expert-review workflow was simulated, so review time, cost and the effect of reviewer disagreement were not measured. The benchmark replication was a close re-implementation and not bit-exact.

\textbf{Future work.} A second multi-rater dataset would allow the disagreement result to be tested in other countries and with better representation of NOVA 1 and NOVA 2, including Pakistani branded and generic foods. Ingredient lists and nutrient panels should correspond to the exact products rated, and individual votes should be preserved before any adjudication. A prospective workflow study could then measure review time, residual error and cost at specified coverage targets.

\section{Conclusion}
Model uncertainty was associated with expert disagreement in the Braesco marketed-food sample, where all majority classes were NOVA 3 or NOVA 4, and abstention concentrated disputed foods in the simulated review set. The nutrient pipeline also transferred to external human-derived FNDDS foods, and the exact-subset replication found no detectable full-coverage difference from the replicated benchmark model.

These results indicate that calibrated abstention merits further evaluation as a way of allocating expert review. Validation with a second multi-rater protocol, covering a wider range of foods and classes, is the main next step.

\section*{Data availability}
The Open Food Facts snapshot analysed here was downloaded on 9 December 2026, covering 4,954,788 products. It is available from Open Food Facts under the Open Database License (ODbL) 1.0, with individual contents under the Database Contents License (DbCL) 1.0. Derived data release is subject to ODbL share-alike review by the authors before deposit. FNDDS nutrient data and NOVA labels derive from Menichetti et al. (2023) and the accompanying Zenodo deposit (Menichetti and Ravandi 2023), DOI 10.5281/zenodo.7736993. The exact 2,484-food analytical subset was identified from that paper's source data as described in Section~\ref{sec:repmethod}. Braesco et al. (2022) per-item expert assignment counts are publisher supplementary materials of that article. No new human-subject data were collected, and no authors or raters were contacted.

\section*{Code availability}
\emergencystretch=4em The code for this study is hosted at \href{https://github.com/NanaSam0743/nova-abstention-expert-disagreement}{\texttt{https://github.com/\allowbreak NanaSam0743/\allowbreak nova-abstention-\allowbreak expert-disagreement}}. The repository is made publicly available with this preprint. The repository contains preprocessing, family construction, training, grouped validation, calibration, abstention analysis, external and Braesco evaluation, replication, statistical intervals, table and figure reproduction scripts, frozen configurations and seeds, split identifiers for the analytic sample, environment lock files, data download instructions with licence notes, checksums, and a clean-folder smoke rerun of the main pipeline logic.

\section*{Ethics statement}
This study is a secondary analysis of publicly available product databases and published aggregate expert-assignment counts. It involved no human participants, no new expert rating and no personal data. Ethics approval was therefore not required.

\section*{Funding}
No specific funding was received for this work.

\section*{Conflicts of interest}
The authors declare no competing interests.

\section*{Author contributions}
Saqib Hussain Bangash conceived the study, built the datasets and models, ran the analyses and wrote the manuscript. Tanzeel Abbas reviewed the manuscript and contributed to preparing the final draft. Muhammad Atif Saeed supervised the work.

\section*{Acknowledgements}
The authors thank the Open Food Facts contributors, and the authors of the Braesco, Menichetti and Gören datasets and studies on which this secondary analysis depends.

\section*{AI-use disclosure}
AI support was limited to supervised help with code and polishing the manuscript language. The authors checked every assisted output, and the research design, analysis, interpretation, and scientific claims remain the authors' responsibility. No AI system is listed as an author.

\clearpage
\appendix
\setcounter{table}{0}\setcounter{figure}{0}
\renewcommand{\thetable}{A\arabic{table}}
\renewcommand{\thefigure}{A\arabic{figure}}

\section{Benchmark replication detail}\label{app:replication}
Table~\ref{tab:a1} gives replication means over the 15 outer folds on the exact 2,484-food subset, using the metrics reported in Table 3 of Gören et al. (2026). The two SVM AUC values are from the decision function (0.937) and from probability estimates (0.958); the published 0.960 is consistent with probability-based AUC. That is an inference about the original implementation, not a stated fact in Gören et al. (2026).

\begin{table}[htbp]\centering\small
\caption{Replication model performance on the exact 2,484-food subset, means over 15 outer folds. Published histogram gradient boosting: accuracy 0.921, macro-F1 0.814; replicated macro-F1 0.8169 (SD 0.0381).}\label{tab:a1}
\setlength{\tabcolsep}{4pt}
\begin{tabularx}{\textwidth}{@{}>{\raggedright\arraybackslash}Xccccccc@{}}
\toprule
Model & Acc. & Macro-F1 & Weighted F1 & Bal. acc. & Kappa & MCC & Macro AUC\\
\midrule
Prior & 0.754 & 0.215 & 0.648 & 0.250 & 0.000 & 0.000 & 0.500\\
Logistic regression & 0.781 & 0.597 & 0.802 & 0.704 & 0.551 & 0.571 & 0.919\\
Support vector machine & 0.873 & 0.720 & 0.877 & 0.753 & 0.703 & 0.706 & 0.937 / 0.958\\
Random forest & 0.909 & 0.788 & 0.907 & 0.763 & 0.771 & 0.773 & 0.977\\
Histogram gradient boosting & 0.925 & 0.817 & 0.924 & 0.798 & 0.813 & 0.814 & 0.979\\
\bottomrule
\end{tabularx}
\end{table}

Corrected repeated-cross-validation comparisons against histogram gradient boosting, Holm adjusted over four comparisons, gave: against Prior, difference 0.602, p below 0.001; against logistic regression, 0.220, p below 0.001; against SVM, 0.097, p = 0.003; against random forest, 0.029, p = 0.102, not significant. The conclusions match the published ones in all four comparisons.

Figure~\ref{fig:a1} shows the out-of-fold confusion matrix for histogram gradient boosting in the first repetition, in which each of the 2,484 foods is predicted once. Published diagonals implied by the per-class recall in Gören et al. (2026) are 190 / 31 / 271 / 1,792, against 190 / 25 / 282 / 1,799 here. NOVA 1 is exact and NOVA 4 near-exact; the NOVA 2 and NOVA 3 split differs by 6 to 11 foods, which is expected with about 10 NOVA 2 foods per fold and unknown fold assignments.

\begin{center}\begin{minipage}{\textwidth}\centering\includegraphics[width=0.58\textwidth]{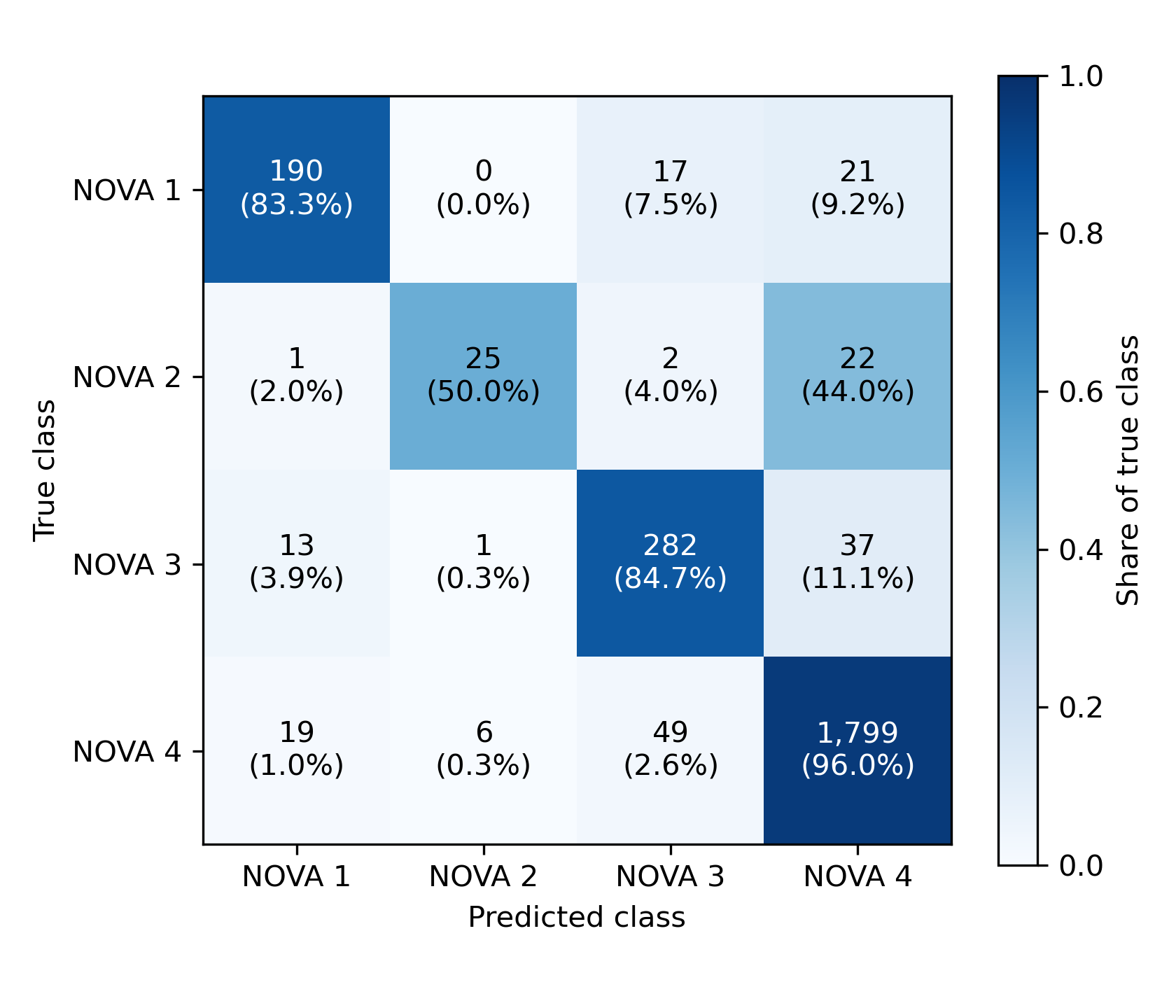}\captionof{figure}{Replication confusion matrix for histogram gradient boosting on the exact 2,484-food subset, corresponding to Figure 4 of Gören et al. (2026); first repetition, out-of-fold. Rows are true NOVA class and columns are predicted class; cells give counts and shares of the true class. Pooled accuracy was 0.924 and pooled macro-F1 0.809.}\label{fig:a1}\end{minipage}\end{center}

\section{External FNDDS detail}\label{app:fndds}
All results in this appendix are for the seed-42 vector-calibrated LightGBM model on the 2,971 FNDDS foods, with calibrators and thresholds fitted on Open Food Facts only.

\textbf{Selective prediction.} At an 80\% target, 80.6\% of foods were retained, with selective accuracy 0.874 and selective macro-F1 0.743. At a 90\% target, 89.7\% were retained, with selective macro-F1 0.728; at a 70\% target, 72.1\% were retained, with selective macro-F1 0.768.

\textbf{Per-class results and calibration.} Seed-42 accuracy was 0.8179, macro-F1 0.6975, balanced accuracy 0.683, top-label ECE 0.023 (10 equal-width bins) and Brier score 0.272. Raw probabilities gave accuracy 0.7792, macro-F1 0.6739 and ECE 0.019. Table~\ref{tab:a2} gives per-class values.

\begin{table}[htbp]\centering\small
\caption{External FNDDS per-class results, seed-42 LightGBM with vector calibration. ECE-OvR is one-vs-rest expected calibration error.}\label{tab:a2}
\begin{tabularx}{0.9\textwidth}{@{}Xcccccc@{}}
\toprule
True class & Support & Precision & Recall & F1 & Mean predicted & ECE-OvR\\
\midrule
NOVA 1 & 339 & 0.621 & 0.835 & 0.712 & 0.146 & 0.032\\
NOVA 2 & 54 & 0.886 & 0.574 & 0.697 & 0.014 & 0.006\\
NOVA 3 & 466 & 0.565 & 0.412 & 0.476 & 0.193 & 0.036\\
NOVA 4 & 2,112 & 0.899 & 0.911 & 0.905 & 0.647 & 0.065\\
\bottomrule
\end{tabularx}
\end{table}

Confusion counts, with rows true and columns predicted NOVA 1 to 4, were: NOVA 1, 283/0/14/42; NOVA 2, 3/31/0/20; NOVA 3, 120/0/192/154; NOVA 4, 50/4/134/1,924. NOVA 3, the middle processing class, had the lowest recall (0.412), with errors divided between NOVA 1 and NOVA 4 predictions. This pattern is consistent with transporting a nutrient-only model trained on branded products to human-derived foods without ingredient lists. NOVA 2 recall was 0.574, based on 54 foods.

\section{Workflow simulation: expert-reliability sensitivity}\label{app:workflow}
The main workflow scenarios (Section~\ref{sec:abstention}) treat the expert as correct on every reviewed item. Table~\ref{tab:a3} varies assumed expert reliability at the same 80\% target-coverage threshold, seed 42, with temperature scaling. Reliability here is an assumption for sensitivity analysis, not a measured property of any reviewer. Expected errors per 1,000 are the errors among accepted items plus the assumed expert error rate multiplied by the number reviewed, so the review cost is unchanged across rows: 202 reviews per 1,000 for the Open Food Facts ingredient model (58.0 errors per 1,000 with no review, of which 12.0 were among accepted products) and 217 per 1,000 for Braesco (108.3 errors per 1,000 with no review, of which 16.7 were among accepted foods).

\begin{table}[htbp]\centering\small
\caption{Expected errors per 1,000 items under assumed expert reliability, 80\% target coverage, seed 42. Changes are relative to no review; negative values are fewer errors.}\label{tab:a3}
\begin{tabularx}{0.9\textwidth}{@{}Xcccc@{}}
\toprule
 & \multicolumn{2}{c}{Open Food Facts ingredient} & \multicolumn{2}{c}{Braesco}\\
\cmidrule(lr){2-3}\cmidrule(l){4-5}
Assumed expert reliability & Errors/1,000 & Change & Errors/1,000 & Change\\
\midrule
70\% & 72.5 & $+$14.5 & 81.7 & $-$26.7\\
80\% & 52.4 & $-$5.7 & 60.0 & $-$48.3\\
90\% & 32.2 & $-$25.8 & 38.3 & $-$70.0\\
95\% & 22.1 & $-$35.9 & 27.5 & $-$80.8\\
\bottomrule
\end{tabularx}
\end{table}

On Open Food Facts, where most reviewed predictions were already correct against the rule-derived labels, a reviewer who was only 70\% correct would increase total errors, whereas the Braesco review set contained enough model errors for review to reduce errors at every reliability shown. For the Open Food Facts ingredient model at seed 42, if the expert were 90\% correct on reviewed items, the breakeven point would lie beyond about 80\% coverage.

\section{Braesco robustness: intervals, subgroups, thresholds, influence}\label{app:braesco}
\textbf{Intervals.} Intervals are computed as described in Section~\ref{sec:braescomethod}. Temperature scaling: rho 0.8502 [0.794, 0.886], disputed-food AUC 0.9044 [0.849, 0.951], majority agreement 0.8889 [0.833, 0.939], Brier score against vote distributions 0.0734 [0.052, 0.096]. Vector scaling: rho 0.8414 [0.778, 0.883], AUC 0.9105 [0.856, 0.956], agreement 0.9222 [0.878, 0.961], Brier 0.0647 [0.047, 0.084]. Dirichlet Brier was 0.0632 [0.046, 0.082], against 0.1082 for the global empirical vote baseline.

\textbf{Influence.} Under leave-one-food-out (temperature scaling), rho ranged from 0.847 to 0.859 and AUC from 0.900 to 0.912 when each food was removed in turn; the largest single-food change in rho was 0.009.

\textbf{Subgroups.} Within majority classes (temperature scaling, mean over three seeds), rho was 0.795 (SD 0.014) within the 102 NOVA 4-majority foods and 0.260 (SD 0.082) within the 18 NOVA 3-majority foods. A rank correlation based on 18 foods is imprecise, and a larger multi-rater sample would be needed to estimate the NOVA 3 subgroup association reliably. Partial Spearman correlation controlling for majority class (seed-mean uncertainty, rank residuals) was 0.795. Controlling for majority share itself, partial rho was 0.121. This last quantity is bounded by construction, because vote entropy is largely determined by majority share, so removing majority share also removes much of the disagreement signal. The main analysis therefore concerns separation of clear from disputed foods.

\textbf{Disputed-threshold sensitivity.} With temperature scaling and three-seed means, defining disputed as majority share below 50\% (8 foods) gave AUC 0.872 and top-20\% capture 75.0\%; below 60\% (17 foods, primary) AUC 0.904 and capture 68.6\%; below 70\% (29 foods) AUC 0.950 and capture 67.8\%. Vector scaling gave AUC 0.893, 0.911 and 0.952 at the same thresholds.

\section{Selective prediction: AURC and baselines at equal coverage}\label{app:selective}
Table~\ref{tab:a4} compares rankings on the Open Food Facts family-grouped test partition at seed 42 (18,012 products). Risk is the error rate on the accepted fraction; AURC integrates risk over coverage (lower is better) and is reported over coverage 50 to 100\%. Calibrated uncertainty is 1 minus the maximum Dirichlet-calibrated probability; the raw-confidence baseline ranks by uncalibrated maximum probability; random abstention is one seeded random ranking, whose expected risk equals full-coverage risk.

\begin{table}[htbp]\centering\small
\caption{Area under the risk-coverage curve (AURC) and risk at fixed coverage, Open Food Facts family-grouped test, seed 42, 18,012 products.}\label{tab:a4}
\begin{tabularx}{0.9\textwidth}{@{}Xcccc@{}}
\toprule
Model and ranking & AURC 50--100 & Risk at 70\% & Risk at 80\% & Risk at 90\%\\
\midrule
Ingredient, calibrated & 0.0149 & 0.0082 & 0.0141 & 0.0231\\
Ingredient, raw confidence & 0.0164 & 0.0088 & 0.0151 & 0.0276\\
Ingredient, random & 0.0514 & 0.0518 & 0.0502 & 0.0518\\
Nutrient, calibrated & 0.1123 & 0.0956 & 0.1211 & 0.1503\\
Nutrient, raw confidence & 0.1236 & 0.1079 & 0.1328 & 0.1617\\
Nutrient, random & 0.1836 & 0.1847 & 0.1849 & 0.1845\\
\bottomrule
\end{tabularx}
\end{table}

At exact ranked 80\% coverage, selective macro-F1 was 0.971 (ingredient, calibrated) against 0.968 (raw confidence) and 0.914 (random), and 0.862 (nutrient, calibrated) against 0.860 and 0.804. Full-coverage macro-F1 at seed 42 was 0.908 and 0.807. Because selective scores improve partly through removal of uncertain cases, rankings are compared at the same coverage.

Paired bootstrap intervals for the AURC differences (2,000 resamples of the 18,012 test products, percentile intervals, same seeded random rankings as above) exclude zero in all four comparisons: ingredient calibrated minus raw confidence, difference $-$0.0015 [$-$0.0020, $-$0.0010]; ingredient calibrated minus random, $-$0.0365 [$-$0.0393, $-$0.0337]; nutrient calibrated minus raw, $-$0.0114 [$-$0.0132, $-$0.0096]; nutrient calibrated minus random, $-$0.0713 [$-$0.0752, $-$0.0674]. The differences from raw-confidence ranking were small in absolute terms. AURC differences were calculated from unrounded values, so they may differ in the last decimal place from differences between the rounded values in the table.

\section{Calibration detail on Open Food Facts}\label{app:calibration}
Results are for the family-grouped test partition at seed 42 (18,012 products). ECE is top-label expected calibration error with 10 equal-width confidence bins. Nutrient model: raw ECE 0.0111, temperature 0.0131, vector 0.0041, Dirichlet 0.0051; Brier score 0.2787 raw to 0.2643 Dirichlet. Ingredient model: raw ECE 0.0062, temperature 0.0062, vector 0.0070, Dirichlet 0.0088; Brier score 0.0897 raw to 0.0823 Dirichlet. Reliability diagrams are shown in Figure~\ref{fig:a2}.

Class-wise, Dirichlet calibration brought mean predicted probability close to prevalence for every class: nutrient NOVA 3 mean prediction 0.293 raw against prevalence 0.243, corrected to 0.243; nutrient NOVA 4, 0.523 against 0.587, corrected to 0.586. One-vs-rest ECE under Dirichlet calibration was at most 0.007 per class for the nutrient model and at most 0.011 for the ingredient model.

\begin{center}\begin{minipage}{\textwidth}\centering\includegraphics[width=0.88\textwidth]{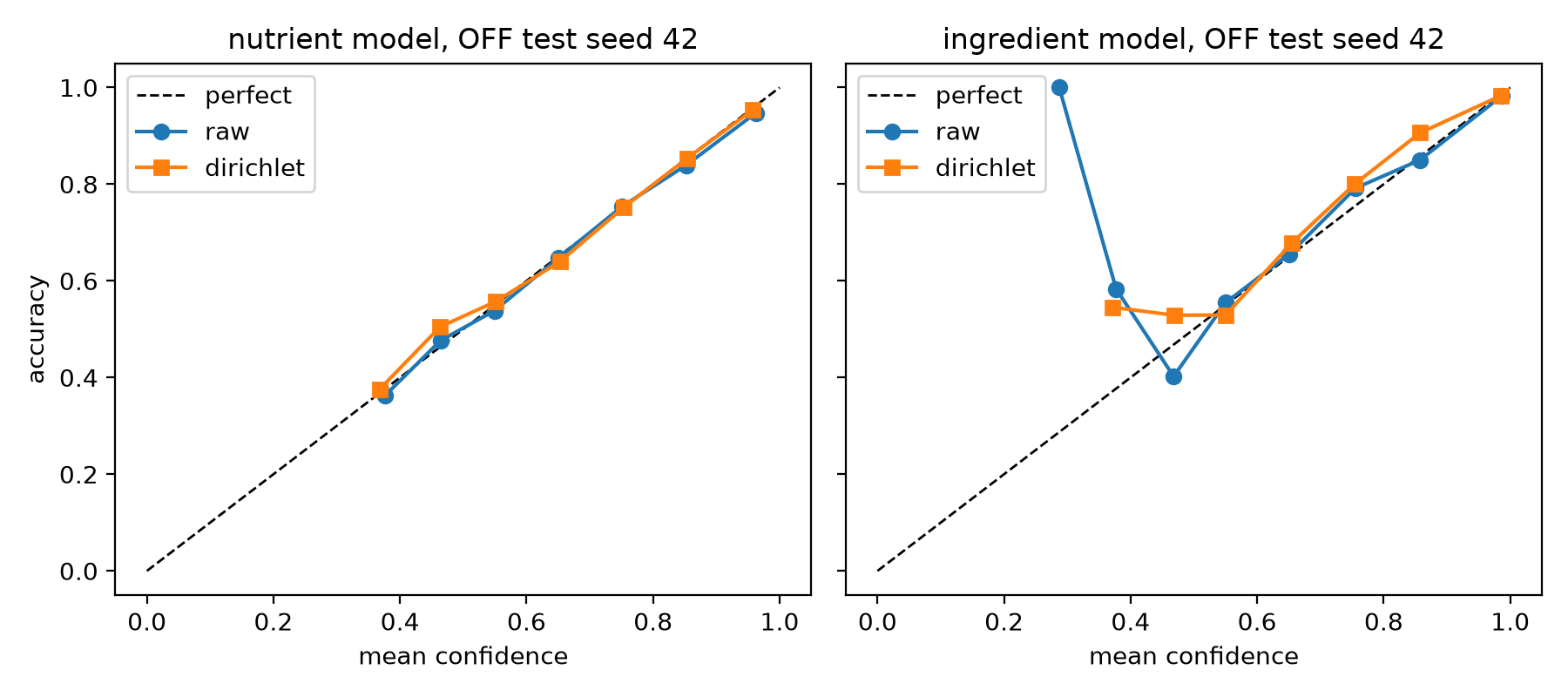}\captionof{figure}{Reliability diagrams, Open Food Facts family-grouped test, seed 42, 10 equal-width confidence bins. Raw probabilities against Dirichlet calibration for the nutrient and ingredient models. Calibrators were fitted on the grouped calibration partition only.}\label{fig:a2}\end{minipage}\end{center}

Calibration fitted on rule-derived Open Food Facts labels transferred to the Braesco vote distributions in Brier score (Appendix~\ref{app:braesco}) and to FNDDS hard labels in accuracy and macro-F1 (Appendix~\ref{app:fndds}). Because the label-generating processes differ, this transfer should be regarded as an empirical observation in these datasets.

\section{Product-family grouping audit}\label{app:families}
The family key is defined in Section~\ref{sec:families}. Examples from a stratified audit sample of 100 multi-product families (seed 42) include: Barilla ``Spicchi di Sole'' listed twice with different ingredient formulations; Fleury Michon ``Box Maxi Cheesy'' beef and chicken variants; Battaglio ``Avocado Hass'' capitalisation variants; and Hamburger Helper ``Cheeseburger Macaroni'' under two name orders. Intended variant merging also occurs, for example flavour variants of one product grouped together, which is correct for family-grouped validation even though it over-merges relative to exact SKU identity. In the audit sample, 81 of 100 families carried a single NOVA group. Under-merging remains. Multilingual flavour words, differing first category tags and brand spelling variants split some true families. Grouping is therefore a partial leakage control.

A deterministic proxy audit of the same 100-family sample compared the first two listed products in each family. No human labels were collected, so this is a rule-based check, not a manual audit. Of the 100 pairs, 93 had name-token Jaccard at least 0.34 or token containment. The 7 flagged pairs were flavour or pack-size variants on inspection of the names, for example orange versus pineapple slices, and 5-pack versus 8-pack croissants. These are intended variant merges, not false merges. The proxy false-merge rate is therefore at most 7\% for this sample. Screening all 4,950 cross-family pairs in the sample for name-token Jaccard at least 0.6 found 9 high-similarity pairs. Eight were generic names under different brands, for example extra virgin olive oil under two brands, and were correctly kept separate. The single same-brand candidate (``Ice cream'' versus ``Premium ice cream'') is a possible missed merge, 1 of 33 same-brand cross-family pairs checked. These proxy checks do not replace a human audit.

In a cross-partition check on the analytic sample, for each of seeds 42, 1 and 2, all 106,572 constructed families lie entirely within one of the training, calibration or test partitions; zero families cross partitions. Near-duplicates that the constructed key fails to merge can still cross partitions.

\end{document}